%% file: Wang.tex
\documentclass[letterpaper]{article} % DO NOT CHANGE THIS
\usepackage{aaai2027}  % DO NOT CHANGE THIS
\usepackage[hyphens]{url}  % DO NOT CHANGE THIS
\usepackage{graphicx} % DO NOT CHANGE THIS
\usepackage{natbib}  % DO NOT CHANGE THIS AND DO NOT ADD ANY OPTIONS TO IT
\usepackage{caption} % DO NOT CHANGE THIS AND DO NOT ADD ANY OPTIONS TO IT
\usepackage{algorithm}
\usepackage{algorithmic}

\usepackage{newfloat}
\usepackage{listings}
\DeclareCaptionStyle{ruled}{labelfont=normalfont,labelsep=colon,strut=off} % DO NOT CHANGE THIS
\floatstyle{ruled}
\newfloat{listing}{tb}{lst}{}
\floatname{listing}{Listing}

\usepackage{booktabs}

\usepackage{xspace}

\usepackage{amssymb}
\usepackage{amsmath}
\usepackage{dsfont}
\usepackage{multirow}
\usepackage{lipsum}
\usepackage{nicefrac}
\usepackage{circledsteps}
\usepackage{enumitem}
\usepackage{colortbl}

\usepackage{siunitx}
\usepackage{breqn}
\usepackage{subcaption}
\usepackage[capitalize]{cleveref}
\usepackage{duckuments}
\usepackage{tikzducks}
\usepackage{tablefootnote}
\usepackage{pifont} %xmark and cmark
\usepackage{makecell}
\usepackage{tikz}

\usepackage{tcolorbox}
\usepackage{soul}

\definecolor{tloragroup}{HTML}{E8F5E9}  % light green
\definecolor{cloragroup}{HTML}{FFF3E0}  % light orange
\definecolor{dithubgroup}{HTML}{EDE7F6} % light purple

\definecolor{lightgray}{gray}{0.95}
\definecolor{midgray}{gray}{0.55}
\definecolor{steelblue}{HTML}{4D82B7}
\definecolor{davysgrey}{rgb}{0.33, 0.33, 0.33}
\definecolor{LightCyan}{rgb}{0.88,1,1}
\definecolor{ao(english)}{rgb}{0.0, 0.5, 0.0}
\definecolor{lightblue}{rgb}{0.9, 0.95, 1.0}
\definecolor{chiaragray}{rgb}{0.97, 0.97, 0.97} 
\definecolor{warmup}{HTML}{f7d779}
\definecolor{specialization}{HTML}{9fc5fc}

\usepackage[first=0, last=9]{lcg}

\newcommand{\Star}[1]{#1\ensuremath{^*}\kern-\scriptspace}

\newcommand{\odin}[1]{ODinW-#1\xspace}
\newcommand{\methname}{AQPO\xspace} % Si può anche mettere in \texttt{}

\title{Advantage-Guided Query Policy Optimization for Incremental Vision-Language Object Detection}
\author{
    Huaijie Wang,
    De Cheng,
    Lingfeng He,
    Zhipeng Xu,
    Jie Li,
    Nannan Wang,
    Xinbo Gao\corresponding
}
\affiliations{
    Xidian University\\
    huaijie\_wang@stu.xidian.edu.cn,
    dcheng@xidian.edu.cn,
    lfhe@stu.xidian.edu.cn,
    xu\_zhipeng@stu.xidian.edu.cn,
    leejie@mail.xidian.edu.cn,
    nnwang@xidian.edu.cn,
    xbgao@mail.xidian.edu.cn
}

\begin{document}

\maketitle

\begin{abstract}
Incremental Vision-Language Object Detection (IVLOD) requires adapting a pre-trained open-vocabulary detector to sequential downstream tasks without accessing historical data, while learning new objects, mitigating catastrophic forgetting, and preserving inherited zero-shot generalization. Existing IVLOD methods mainly rely on parameter-efficient adaptation or modular updates, but largely overlook the discrete query selection process in GroundingDINO, which determines which visual tokens are forwarded to the decoder and supervised during training. Before current-task adaptation, the pre-update query policy is expected to retain more previous-task information, while directly optimizing deterministic Top-$N_q$ queries on current-task data may shift the query distribution toward the new task and cause forgetting. Inspired by the local KL-proximal property of on-policy reinforcement learning, we propose \textbf{A}dvantage-guided \textbf{Q}uery \textbf{P}olicy \textbf{O}ptimization (\textbf{AQPO}), a plug-in training strategy that reformulates query selection as an on-policy discrete optimization problem. AQPO samples multiple query subsets from the detector-induced query policy with sequential probability decay, evaluates each subset by Hungarian-matched detection quality, and updates the query policy using group-relative advantages. This process can be interpreted as a soft local KL-proximal reweighting from the pre-update policy to the post-update policy, encouraging the adapted query policy to stay close to the original one and thereby helping preserve previous-task information to reduce forgetting. Meanwhile, advantage-guided reweighting reinforces detection-beneficial query subsets, largely maintaining current-task adaptation. Extensive experiments on multiple GroundingDINO-based IVLOD baselines demonstrate that AQPO improves overall performance.
\end{abstract}

\section{Introduction}

Vision-language object detectors (VLODs) \cite{DBLP:conf/iclr/GuLKC22, DBLP:conf/eccv/MaazR0KA022, DBLP:conf/nips/ZhangZ00LDWYHG22, DBLP:conf/cvpr/LiZZYLZWYZHCG22, DBLP:journals/corr/abs-2303-05499}, also known as open-vocabulary detectors, have shown strong capability in recognizing objects beyond a fixed label space through natural-language prompts, which is particularly appealing for real-world applications. However, despite their promising zero-shot capability in general domains, VLODs often underperform in specialized downstream domains and therefore require task-specific adaptation \cite{DBLP:conf/cvpr/LiZZYLZWYZHCG22, DBLP:conf/nips/ZhangZ00LDWYHG22,DBLP:conf/eccv/LiH16, DBLP:conf/cvpr/RebuffiKSL17}. In practical deployments, such downstream tasks usually arrive sequentially, while storing all historical data is often infeasible due to memory or privacy constraints. This naturally motivates {Incremental Vision-Language Object Detection} (IVLOD) \cite{ZiRa,DitHub}, where a pre-trained vision-language detector must incrementally adapt to new tasks while preserving previously acquired detection capability and zero-shot generalization.

\begin{figure}[t]
\centering
\includegraphics[width=\linewidth]{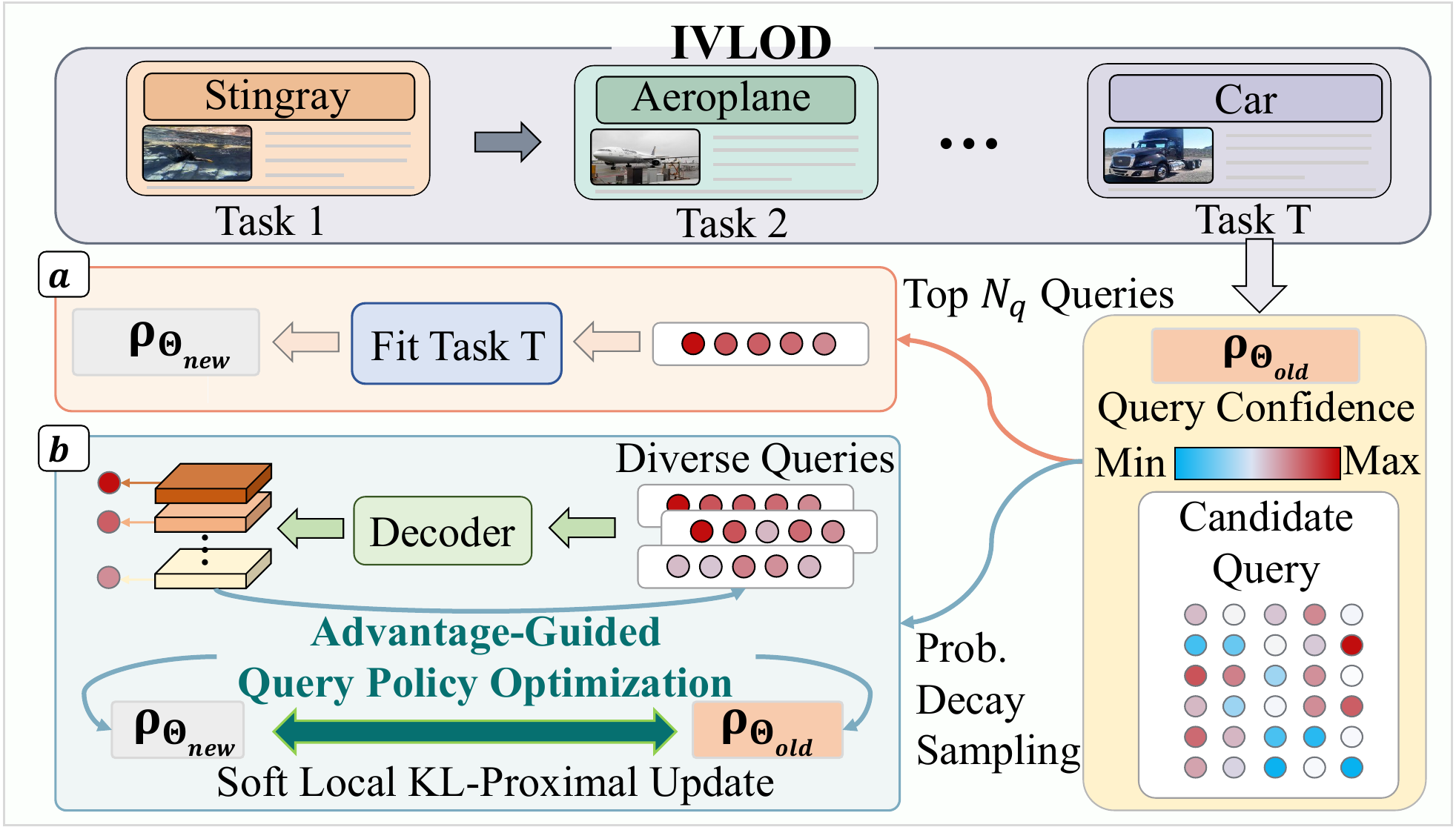}
\caption{Comparison between (a) deterministic Top-$N_q$ query selection in conventional GroundingDINO-based IVLOD and (b) the proposed AQPO with on-policy query optimization.}
\label{fig:intro_motivation}
\end{figure}

The core challenge of IVLOD is to learn new-task objects while mitigating catastrophic forgetting and preserving the zero-shot capability inherited from the pre-trained open-vocabulary detector. Existing GroundingDINO-based IVLOD methods mainly pursue this balance through parameter-efficient adaptation or modular updates, such as reparameterizable branches~\cite{ZiRa} and expert merging~\cite{DitHub}. However, they largely overlook the query selection process in GroundingDINO. Specifically, GroundingDINO assigns text-conditioned scores to candidate image tokens and deterministically selects the Top-$N_q$ tokens as decoder queries. Since these selected queries determine which visual tokens are decoded and supervised by Hungarian matching, query selection is a natural yet underexplored interface for controlling incremental adaptation.

This observation raises a key question: how can we optimize discrete query selection so that the model remains close to its original behavior for forgetting mitigation, while still adapting effectively to the current task? As illustrated in Fig.~\ref{fig:intro_motivation}(a), before current-task adaptation, the old query policy $\rho_{\Theta_{\mathrm{old}}}$ is expected to encode more previous-task information in its query distribution. Directly optimizing deterministic Top-$N_q$ queries on current-task data may shift the query distribution toward the new task, increasing policy drift from the original detector and the risk of forgetting. Recent studies on reinforcement learning, especially RL's Razor~\cite{RL_Razor}, suggest that on-policy optimization tends to update a model by sampling from its own distribution and reweighting sampled outputs according to rewards, leading to local KL-proximal changes around the original distribution. This property is well aligned with GroundingDINO query selection: query subsets can be sampled from the detector-induced query distribution and updated according to their downstream detection quality. A straightforward alternative is to regularize the KL divergence between old and new query scores. However, such score-level KL is unreliable for IVLOD: query scores are only marginal pre-decoder confidences and cannot represent the full detector distribution involving decoding, text-conditioned prediction, box regression, and Hungarian matching. Moreover, without historical data, the KL term can only be computed on current-task images, making it a biased proxy for preserving previous-task and zero-shot behavior.

Following this principle, we propose \textbf{AQPO}, an \textbf{A}dvantage-guided \textbf{Q}uery \textbf{P}olicy \textbf{O}ptimization strategy for GroundingDINO-based IVLOD.  As shown in Fig.~\ref{fig:intro_motivation}(b), AQPO takes the query policy before current-task adaptation, denoted as $\rho_{\Theta_{\mathrm{old}}}$, as the starting distribution, which is expected to retain more previous-task information. Instead of directly fitting deterministic Top-$N_q$ queries to current-task data, AQPO reformulates query selection as an on-policy discrete optimization problem: it samples candidate query subsets from the detector-induced policy, evaluates them by Hungarian-matched detection quality, and updates the policy through group-relative advantage reweighting. 
This update can be interpreted as a soft local KL-proximal reweighting, which encourages the post-update query policy $\rho_{\Theta_{\mathrm{new}}}$ to remain close to the pre-update policy $\rho_{\Theta_{\mathrm{old}}}$ while adapting toward detection-beneficial query subsets.
In this way, AQPO is designed to mitigate forgetting by better preserving previous-task information in the query distribution, while maintaining current-task learning through advantage-guided reinforcement of high-reward query subsets. 
Our main contributions are as follows: 1) We propose \textbf{AQPO}, an advantage-guided query policy optimization strategy that reformulates deterministic Top-$N_q$ selection as an on-policy discrete optimization problem for GroundingDINO-based IVLOD. 
2) AQPO introduces probability decay sampling and group-relative advantage reweighting to update the query policy from its pre-update state to its post-update state, achieving a better stability-plasticity trade-off between preserving previous-task information and adapting to detection-beneficial query subsets.
3) Extensive experiments across multiple baselines and benchmarks demonstrate that AQPO improves incremental performance and forgetting metrics while preserving current-task learning and inherited zero-shot capability.

\section{Related Work}
\noindent\textbf{Reinforcement Learning.}
Reinforcement learning \cite{rlhf,ppo,grpo,bi2024deepseek} has become an important paradigm for optimizing models beyond direct supervised learning, especially when the optimization target involves discrete sampling and reward-driven credit assignment. Representative methods such as Proximal Policy Optimization (PPO) \cite{ppo} and Group Relative Policy Optimization (GRPO) \cite{grpo,guo2025deepseek} update policies using samples drawn from the current model distribution, with GRPO further estimating advantages from relative rewards within sampled groups for efficient group-wise optimization. Recent analysis such as RL's Razor \cite{RL_Razor} suggests that on-policy updates tend to stay close to the base policy by locally reweighting samples from the model's own distribution, which is desirable for continual adaptation where excessive distributional shift may aggravate forgetting. Motivated by these observations, we adopt a reinforcement learning perspective to optimize the discrete query selection process in GroundingDINO-based detection, where sampled query subsets can be evaluated by downstream detection rewards and optimized through group-relative advantages.

\noindent\textbf{Incremental Vision-Language Object Detection.}
Incremental learning aims to adapt models to sequential tasks while preserving previously acquired knowledge~\cite{CatastrophicInterference1989McCloskey,ConnectionistModels1990Ratcliff}. Existing methods mainly alleviate forgetting through parameter-efficient tuning~\cite{lora,he2026task,DPR,PAPT}, regularization~\cite{ewc,EKPC}, distillation~\cite{hou2019learning,tao2020few,StPR}, or modular updates~\cite{serra2018overcoming,mallya2018packnet,liang2024inflora,CKAA,wang2026sears,PADG,RD-MLDG}. Incremental Vision-Language Object Detection (IVLOD) further extends this problem to pre-trained open-vocabulary detectors, requiring the model to learn new downstream tasks while preserving old-task behavior and zero-shot capability~\cite{ZiRa,DitHub}. Recent IVLOD methods typically focus on how to update or allocate model parameters, such as selective fine-tuning~\cite{TFA}, parameter-efficient adaptation~\cite{AT,ZiRa}, and modular specialization~\cite{DitHub}. In contrast, we focus on an underexplored training-time decision in GroundingDINO: query selection. Since deterministic Top-$N_q$ selection decides which visual tokens enter the decoder and receive matching supervision, we reformulate this discrete process as an on-policy query optimization problem, enabling reward-guided query exploration while avoiding rigid score-level KL constraints on biased current-task data.

\begin{figure*}[t]
\centering
\includegraphics[width=\linewidth]{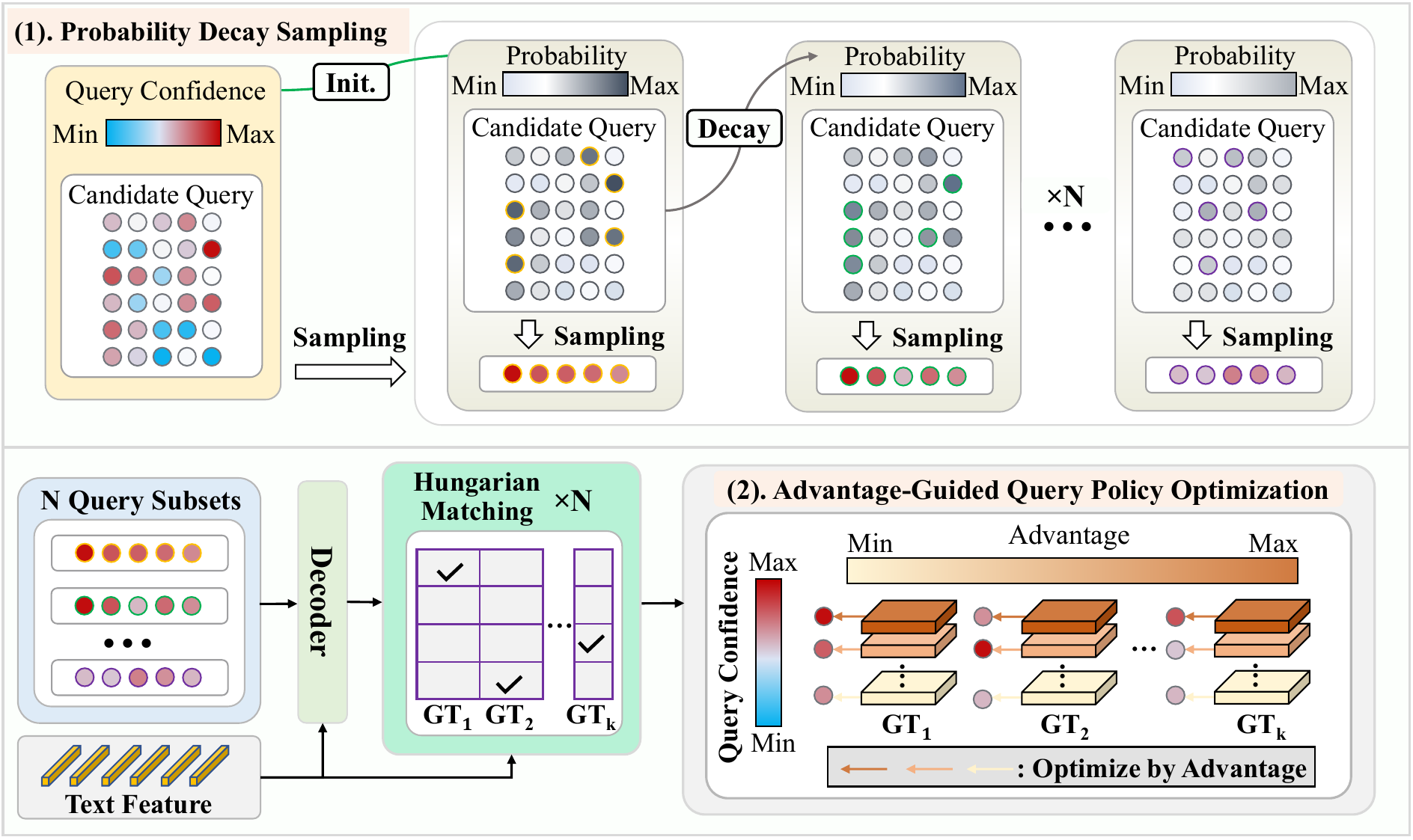}
\caption{{Overview of AQPO.}
{(1)} \emph{Probability Decay Sampling:} AQPO converts text-conditioned query scores into a sampling policy and draws $N$ query subsets, each with $N_q$ queries. The probabilities of previously selected queries are decayed by a multiplicative factor $(1-\lambda)$ to encourage controlled inter-subset diversity.
{(2)} \emph{Advantage-Guided Query Policy Optimization:} each sampled subset is decoded, evaluated by Hungarian-matched detection quality, converted into rewards, normalized into group-relative advantages, and used to optimize the query policy through advantage-weighted log-likelihood.}
\label{fig:framework_aims}
\end{figure*}

\section{Methodology}
\label{sec:method}

\subsection{Problem Setting}
\label{sec:problem_setting}

We study {Incremental Vision-Language Object Detection} (IVLOD) over a sequence of tasks $\{1,\ldots,T\}$. 
At task $t$, the training set is $\mathcal{D}_t=\{(\mathbf{x},\mathbf{y})\}$, where the input image is $\mathbf{x}\in\mathbb{R}^{H\times W\times 3}$ and the detection annotation is $G=\{(\mathbf{b}_m,c_m)\}_{m=1}^{|G|}$. 
Here, $\mathbf{b}_m\in[0,1]^4$ is a normalized bounding box, and $c_m\in\mathcal{C}_t$ denotes the class label in the current task vocabulary. 
Unlike standard class-incremental learning, IVLOD allows class overlap across tasks; that is, there may exist $t\neq t'$ such that $\mathcal{C}_t\cap\mathcal{C}_{t'}\neq\emptyset$. 
Given a pre-trained open-vocabulary detector $f(\cdot;\mathbf{\Theta}_0)$, let $\mathbf{\Theta}_{t-1}$ denote the model parameters after learning tasks $1,\ldots,t-1$. 
At task $t$, the goal is to adapt the detector from $\mathbf{\Theta}_{t-1}$ to $\mathbf{\Theta}_t$ using only the current-task data $\mathcal{D}_t$, while preserving previously acquired detection capability, especially the zero-shot behavior inherited from pre-training. 
In this work, we keep the GroundingDINO architecture and inference pipeline unchanged, and focus on training-time query selection, aiming to enable reward-guided query exploration while keeping the update local to the detector-induced query distribution.

\subsection{GroundingDINO Query Selection and Matching Cost Matrix}
\label{sec:gdino_query_match}

\noindent\textbf{Query selection.}
Let the encoder output image tokens $\mathbf{X}_I \in \mathbb{R}^{M \times d}$ and text tokens $\mathbf{X}_T \in \mathbb{R}^{N_T \times d}$, where $M$ and $N_T$ denote the numbers of image and text tokens, and $d$ is the embedding dimension. Following GroundingDINO, each image token is assigned a text-conditioned confidence score by taking its maximum similarity to all text tokens, yielding the score vector $\mathbf{z}\in\mathbb{R}^{M}$. The indices of the top-$N_q$ scored image tokens are then selected as
\begin{equation}
\label{eq}
\mathcal{I}=\operatorname{TopK}(\mathbf{z},N_q).
\end{equation}
This deterministic selection step decides which visual tokens are forwarded to the decoder and receive matching-based supervision. Therefore, in IVLOD, it provides a natural discrete decision interface for controlling training-time adaptation.

\noindent\textbf{Hungarian matching cost matrix.}
Given decoder predictions $\{(\hat{\mathbf{b}}_i,\hat{\mathbf{q}}_i)\}_{i=1}^{N_q}$ and the ground-truth set $G=\{(\mathbf{b}_m,c_m)\}_{m=1}^{|G|}$, GroundingDINO computes text-conditioned classification logits by matching each decoder output feature with the text tokens. For a ground-truth instance $y_m$, its classification score is obtained from the corresponding positive text token(s). Based on these classification scores and the predicted boxes, the Hungarian matcher constructs a cost matrix $\mathbf{C}\in\mathbb{R}^{N_q\times |G|}$ with entries
\begin{equation}
\begin{aligned}
    \label{eq:gdino_cost_matrix}
\mathbf{C}_{i,m}
=
\lambda_{\mathrm{cls}}\,
\mathcal{L}_{\mathrm{focal}}\!\big(\sigma(\ell_{i,m})\big)
+\lambda_{\ell_1}\|\hat{\mathbf{b}}_i-\mathbf{b}_m\|_1
\\+\lambda_{\mathrm{giou}}\big(1-\mathrm{GIoU}(\hat{\mathbf{b}}_i,\mathbf{b}_m)\big),
\end{aligned}
\end{equation}

where $\ell_{i,m}$ denotes the text-conditioned classification logit associated with the $m$-th ground-truth instance. The final bipartite assignment is obtained by minimizing the total matching cost.

\subsection{Overall Framework}
\label{sec:framework}
AQPO reformulates training-time query selection in GroundingDINO-based IVLOD as an on-policy discrete optimization problem. Instead of deterministically selecting the Top-$N_q$ queries, AQPO defines a query selection policy over candidate image tokens and samples $N$ query subsets for each training image $\mathbf{x}$. Since query selection is discrete and its quality can only be assessed after decoding and Hungarian matching, AQPO optimizes the policy with advantage signals derived from downstream detection quality, enabling reward-guided query exploration while keeping the update local to the detector-induced query distribution.

As illustrated in Figure~\ref{fig:framework_aims}, AQPO contains two components. \textbf{(1) Probability Decay Sampling} samples multiple query subsets from the detector-induced policy and decays previously selected queries to encourage controlled diversity. \textbf{(2) Advantage-Guided Query Policy Optimization} evaluates each subset with Hungarian-matched detection quality, converts matching costs into group-relative advantages, and optimizes the query policy via an advantage-weighted log-likelihood objective. This provides a soft local reweighting effect that encourages the adapted query policy to stay close to the pre-update policy, which is beneficial for forgetting mitigation. Meanwhile, advantage-guided reweighting reinforces detection-beneficial query subsets, thereby largely maintaining current-task adaptation.

\subsection{Proposed Method: Advantage-Guided Query Policy Optimization (AQPO)}
\label{sec:method_main}

\textbf{Probability Decay Sampling.}
Let $\{z_i\}_{i=1}^{M}$ denote the pre-selection scores produced by the current model with parameters $\mathbf{\Theta}$ for the $M$ candidate queries.
In our implementation, $z_i$ is instantiated by the query-selection scores used in GroundingDINO.
We initialize them as the sampling probabilities of individual queries:
\begin{equation}
\label{eq:cat_base_revise}
\pi_{\mathbf{\Theta}}(i\mid \mathbf{x})
=
\frac{\exp(z_i/\tau)}{\sum_{j=1}^{M}\exp(z_j/\tau)},
\qquad i\in\{1,\ldots,M\},
\end{equation}
where $\tau=1$ is a temperature parameter, and
\begin{equation}
\boldsymbol{\pi}_{\mathbf{\Theta}}(\mathbf{x})
\triangleq
[\pi_{\mathbf{\Theta}}(1\mid\mathbf{x}),\ldots,\pi_{\mathbf{\Theta}}(M\mid\mathbf{x})]^\top\in\mathbb{R}^{M}.
\end{equation}

We then sequentially construct a group of $N$ subsets $\{S^{(k)}\}_{k=1}^{N}$, each with $|S^{(k)}|=N_q$.
Within each subset, we sample \emph{without replacement}.
Across subsets, we encourage controlled exploration by recursively decaying the sampling probabilities of indices selected in earlier subsets.
Starting from $\pi_i^{(1)} \triangleq \pi_{\mathbf{\Theta}}(i\mid\mathbf{x})$, we update the sampling distribution as
\begin{equation}
\label{eq:decay_revise}
\pi_i^{(k+1)}
=
\frac{\pi_i^{(k)}(1-\lambda)^{\mathbb{I}[i\in S^{(k)}]}}
{\sum_{j=1}^{M}\pi_j^{(k)}(1-\lambda)^{\mathbb{I}[j\in S^{(k)}]}},
\quad \lambda\in[0,1).
\end{equation}
Let $\boldsymbol{\pi}^{(k)}=[\pi_1^{(k)},\ldots,\pi_M^{(k)}]^\top\in\mathbb{R}^{M}$. For implementation, subset $k$ is represented by its ordered draw sequence:
\begin{equation}
\mathbf{s}^{(k)}=(s_1^{(k)},\ldots,s_{N_q}^{(k)}), \qquad
s_{n_q}^{(k)} \neq s_{n_q'}^{(k)} \ \text{for}\ n_q \neq n_q',
\end{equation}
with the corresponding unordered subset given by $S^{(k)}=\{\,s^{(k)}_1,\ldots,s^{(k)}_{N_q}\,\}$.
At draw step $n_q$, the renormalized distribution excluding previously drawn indices is:
\begin{equation}
\label{eq:step_prob_vec_revise}
\pi_i^{(k,n_q)}
=
\frac{\pi_i^{(k)}\mathbb{I}\!\big[i\notin\{s_1^{(k)},\ldots,s_{n_q-1}^{(k)}\}\big]}
{\sum_{j=1}^{M}\pi_j^{(k)}\mathbb{I}\!\big[j\notin\{s_1^{(k)},\ldots,s_{n_q-1}^{(k)}\}\big]}.
\end{equation}
Thus, the tractable likelihood of the ordered action sequence is
\begin{equation}
\label{eq:seq_prob_revise}
\widetilde{p}_{\mathbf{\Theta}}(\mathbf{s}^{(k)}\mid \mathbf{x},\mathbf{s}^{(1:k-1)})
=
\prod_{n_q=1}^{N_q}\pi_{s_{n_q}^{(k)}}^{(k,n_q)},
\end{equation}
with log-likelihood
\begin{equation}
\log \widetilde{p}_{\mathbf{\Theta}}(\mathbf{s}^{(k)}\mid \mathbf{x},\mathbf{s}^{(1:k-1)})
=
\sum_{n_q=1}^{N_q}\log \pi_{s_{n_q}^{(k)}}^{(k,n_q)}.
\end{equation}

\begin{table*}[t]
\centering
\setlength{\tabcolsep}{3.1pt}
\begin{tabular}{c>{\columncolor{gray!12}}c*{14}{c}}
\toprule
Method & \textbf{Avg}& \textbf{ZCOCO}  & Ae & Aq & Co & Eg & Mu & Pa & Pv & Pi & Po & Ra & Sh & Th & Ve \\
\midrule
G-Dino & $46.70$&$47.37$   & $19.10$ & $20.75$ & $64.72$ & $56.96$ & $25.39$ & $54.49$ & $54.80$ & $65.97$ & $22.08$ & $62.22$ & $32.84$ & $70.62$ & $57.15$ \\
\midrule
TFA &$47.93$  & $30.97$ & $23.80$ & $30.65$ & $67.21$ & $61.77$ & $30.52$ & $50.23$ & $47.73$ & $60.91$ & $29.25$ & $61.72$ & $31.42$ & $66.23$ & $61.61$ \\
iDETR & $58.71$& $37.32$  & $32.64$ & $46.65$ & $70.99$ & $68.56$ & ${55.32}$ & $58.88$ & $64.48$ & $71.01$ & $50.33$ & $63.30$ & $39.19$ & $77.12$ & $64.80$ \\
AT & $51.14$& $42.30$  & $23.62$ & $39.90$ & ${72.32}$ & $65.51$ & $31.47$ & $50.48$ & $60.51$ & $66.07$ & $39.09$ & $53.50$ & $34.04$ & $68.07$ & $60.23$ \\
OW-DETR & $55.58$ & $31.22$ & $28.46$ & $43.78$ & $70.54$ & $67.78$ & $43.84$ & $56.75$ & $63.13$ & $69.51$ & $45.16$ & $58.99$ & $36.99$ & $74.42$ & $63.20$ \\
CL-DETR &  $57.26$ &$32.15$ & $29.35$ & $45.15$ & $71.94$ & ${69.90}$ & $45.21$ & $58.52$ & $65.10$ & ${71.68}$ & $46.58$ & $60.83$ & $38.14$ & $76.74$ & $65.18$ \\
ZiRA & $59.73$ & $46.06$ & $32.81$ & $48.19$ & $70.33$ & $69.67$ & $59.33$ & $58.05$ & $64.04$ & $70.67$ & $50.06$ & $67.49$ & $45.51$ & $76.76$ & $63.54$ \\
T-LoRA
& $52.29$& $47.34$  & $\textbf{19.08}$ & $\textbf{20.93}$ & $69.12$ & $\textbf{74.38}$ & $\textbf{27.02}$ & $\textbf{65.05}$ & $54.62$ & $70.82$ & $51.07$ & ${70.32}$ & $31.72$ & $69.48$ & $56.17$ \\
\rowcolor{gray!12}
+\methname
& $\textbf{53.39}$& $\textbf{47.44}$  & ${18.97}$ & ${20.84}$ & $\textbf{70.46}$ & ${73.89}$ & ${26.37}$ & ${63.54}$ & $\textbf{54.82}$ & $\textbf{72.03}$ & $\textbf{57.76}$ & $\textbf{74.88}$ & $\textbf{32.77}$ & $\textbf{70.75}$ & $\textbf{56.95}$ \\

C-LoRA &  $54.91$& $\textbf{48.06}$ & $26.99$ & $26.70$ & $68.05$ & $\textbf{74.45}$ & $\textbf{35.99}$ & $59.70$ & ${64.05}$ & $69.96$ & $50.61$ & $67.48$ & $34.69$ & $73.79$ & $61.37$ \\
\rowcolor{gray!12}
+\methname & $\textbf{58.12}$& $48.05$  & $\textbf{33.56}$ & $\textbf{30.47}$ & $\textbf{72.59}$ & ${74.06}$ & $35.61$ & $\textbf{60.01}$ & $\textbf{64.08}$ & $\textbf{71.31}$ & $\textbf{56.55}$ & $\textbf{75.89}$ & $\textbf{39.67}$ & $\textbf{76.91}$ & $\textbf{64.81}$ \\

DitHub &  $61.32$ & $47.19$ & $33.87$ & $46.11$ & $69.03$ & $72.92$ & $\textbf{55.48}$ & $51.32$ & ${70.29}$ & ${71.09}$ & $55.04$ & $\textbf{76.58}$ & ${51.81}$ & $75.89$ & $\textbf{67.77}$ \\
\rowcolor{gray!12}
+\methname & $\textbf{63.76}$ & $\textbf{47.49}$ & $\textbf{37.51}$ & $\textbf{51.88}$ & $\textbf{72.29}$ & $\textbf{74.15}$ & $55.08$ & $\textbf{63.40}$ & $\textbf{70.80}$ & $\textbf{71.68}$ & $\textbf{55.96}$ & ${75.90}$ & $\textbf{52.60}$ & $\textbf{79.88}$ & $67.73$ \\

\bottomrule

\end{tabular}
\caption{Comparison of mAP values across \odin{13} tasks. {Avg} represents the average across the $13$ tasks, while zero-shot performance is reported in the {ZCOCO} column. Bold indicates better results.}
\label{tab:main}
\end{table*}

\begin{table*}[t]
\centering
\setlength{\tabcolsep}{8pt}
\scalebox{1}{
\begin{tabular}{c>{\columncolor{gray!12}}cccccccccccccc}
\toprule
Method
& \textbf{Avg}
& \textbf{ZCOCO}
& Ae
& Hw
& Pv
& Sd
& Th
& Ve \\
\midrule
GDino & 53.15 &47.41  & 45.12 & 67.54& 58.11 & 25.84 &70.40 &51.87\\
iDETR &  59.02& 37.42 & 49.69 & 67.76& 67.72 & 35.95 &78.44 &54.58\\
AT & 56.89& 44.94  & 46.89 & 65.79& 67.28 & 30.56&75.98 &54.83\\
ZiRa &  57.63& 44.43 & 39.92 &68.00& 64.90& 46.26 &77.26&49.47\\
T-LoRA     &  54.58& {47.52} & \textbf{45.53} & 70.58 & 59.23 & 25.61 & 73.82 & \textbf{52.71} \\
\rowcolor{gray!12}
+\methname &\textbf{55.27} & \textbf{47.56}  & {44.86} & \textbf{72.81} & \textbf{59.68} & \textbf{26.18} & \textbf{75.81} & 52.31\\
C-LoRA     & 56.52&\textbf{46.97}  & 45.40 & {67.81} & 69.47 & 32.55 & 73.32 & 50.55 \\
\rowcolor{gray!12}
+\methname & \textbf{62.38}& {46.92}  & \textbf{50.91} & \textbf{72.46} & \textbf{70.15} & \textbf{45.16} & \textbf{80.37} & \textbf{55.21} \\
DitHub     & 61.40 & {46.23} & 50.82 & {70.65} & 68.37 & \textbf{47.15} & 79.00 & {52.40} \\
\rowcolor{gray!12}
+\methname &  \textbf{63.05}& \textbf{46.61} & \textbf{51.36} & \textbf{70.87} & \textbf{71.11} & {45.37} & \textbf{80.35} & \textbf{59.25} \\
\bottomrule
\end{tabular}}
\caption{Comparison of mAP values across ODinW-O tasks. {Avg} represents the average across the $6$ tasks, while zero-shot performance is reported in the {ZCOCO} column. Bold indicates better results.}
\label{tab:odwinwo}
\end{table*}

\noindent\textbf{Advantage-Guided Query Policy Optimization.}
To address the non-differentiability caused by discrete query selection, we adopt an advantage-guided reinforcement learning strategy. Specifically, to evaluate the advantage signals of different sampled query subsets, we use Hungarian-matched costs to construct rewards.
Given subset $S^{(k)}$, let $\mathbf{C}^{(k)}\in\mathbb{R}^{N_q\times |G|}$ be the cost matrix defined in Eq.~\eqref{eq:gdino_cost_matrix}.
The Hungarian solver returns an assignment $\sigma^{(k)}:\{1,\ldots,|G|\}\to\{1,\ldots,N_q\}$.
We define the matched cost for each ground truth as
\begin{equation}
\label{eq:matched_cost}
C_m(\mathbf{x},S^{(k)}) \triangleq \mathbf{C}^{(k)}_{\sigma^{(k)}(m),m},
\quad m=1,\ldots,|G|.
\end{equation}
We then convert costs into rewards using
\begin{equation}
\label{eq:reward_revise}
R_m^{(k)} = -\,\mathrm{stopgrad}\!\big(C_m(\mathbf{x},S^{(k)})\big),
\end{equation}
where $\mathrm{stopgrad}(\cdot)$ blocks gradients through the reward computation, so that the query policy is updated only through the log-likelihood term.

To stabilize credit assignment across objects of different difficulty, we normalize rewards \emph{per ground truth} across the $N$ sampled subsets:
\begin{equation}
\label{eq:stats_revise}
\mu_m=\frac{1}{N}\sum_{k=1}^{N}R_m^{(k)},
\qquad
\nu_m=\sqrt{\frac{1}{N}\sum_{k=1}^{N}\big(R_m^{(k)}-\mu_m\big)^2}.
\end{equation}
The subset-level advantage is then defined as
\begin{equation}
\label{eq:adv_revise}
\widehat{A}^{(k)}
=
\frac{1}{|G|}\sum_{m=1}^{|G|}
\frac{R_m^{(k)}-\mu_m}{\nu_m}.
\end{equation}

We optimize the query policy using an advantage-weighted negative log-likelihood:
\begin{equation}
\label{eq:aims_loss_revise}
\mathcal{L}_{\mathrm{pol}}
=
-\frac{1}{N}\sum_{k=1}^{N}
\widehat{A}^{(k)}
\log \widetilde{p}_{\mathbf{\Theta}}(\mathbf{s}^{(k)}\mid \mathbf{x},\mathbf{s}^{(1:k-1)}).
\end{equation}
This objective increases the likelihood of high-advantage subsets and decreases that of inferior ones. 
On-policy local reweighting can be interpreted as a first-order approximation to a soft KL-proximal update, encouraging the post-update query policy to stay close to the pre-update policy for forgetting mitigation. Meanwhile, advantage-guided reweighting reinforces detection-beneficial query subsets, thereby largely maintaining current-task adaptation.
\noindent\textbf{Total Loss.}
AQPO is a plug-in training objective that optimizes query selection without changing the GroundingDINO architecture or inference pipeline. It is jointly optimized with the original detection loss:
\begin{equation}
\label{eq:total_loss}
\mathcal{L}_{\mathrm{total}}
=
\mathcal{L}_{\mathrm{det}} + w \mathcal{L}_{\mathrm{pol}},
\end{equation}
where $w$ controls the strength of query policy optimization.

\section{Experiments}
\label{sec:experiments}

\begin{table*}[t]
\centering
\setlength{\tabcolsep}{2.5pt}
\begin{tabular}{l>{\columncolor{gray!12}}c*{10}{c}}
\toprule
Method & \textbf{Avg} & \textbf{ZCOCO}
& \makecell[c]{Fog\\LowLight}
& FogRain
& Fog
& \makecell[c]{Indoor\\LowLight}
& \makecell[c]{Indoor\\NormalLight}
& \makecell[c]{LowLight\\Rain}
& LowLight
& NormalLight
& Rain \\
\midrule
GD ZS & $15.65$ & $\textbf{47.40}$ & $13.32$ & $19.56$ & $19.42$ & $15.84$ & $24.77$ & $11.74$ & $16.28$ & $5.81$ & $14.11$ \\
ZiRA & $32.34$ & $44.39$ & $27.60$ & $36.34$ & $29.28$ & $28.28$ & $43.18$ & $30.67$ & $31.73$ & $30.49$ & $33.47$ \\
DitHub & 33.85 & 44.66 & \textbf{29.93}& 34.56 & 28.73 & 32.15& 49.42 & 25.11 & \textbf{33.86} & \textbf{36.23} & 34.66 \\
\rowcolor{gray!22}
+\methname & \textbf{36.15} & 45.00 & 28.24 & \textbf{36.20} & \textbf{32.29} & \textbf{35.09}& \textbf{53.30}& \textbf{30.84} & \textbf{33.86} & 36.15 & \textbf{39.41} \\		
\bottomrule
\end{tabular}
\caption{Domain-wise performance comparison on AODRaw.}
\label{tab:aodraw}
\end{table*}

\begin{table*}[t]
\centering
\setlength{\tabcolsep}{8pt}
\scalebox{1}{
\begin{tabular}{lcccccccc}
\toprule
Method
& \textbf{Avg}
& \textbf{ZCOCO}
& $AP^n \uparrow$
& $F_{AP} \downarrow$
& $AP_{50}^n \uparrow$
& $F_{AP_{50}} \downarrow$
& $AP_{75}^n \uparrow$
& $F_{AP_{75}} \downarrow$\\
\midrule
T-LoRA
&52.29
&47.34
& \textbf{53.62}
& 1.33
& \textbf{68.75}
& 1.19
& \textbf{60.43}
& 1.73\\
+$\mathcal{L}_{kl}$
&\ul{52.55}
&\ul{47.39}
&52.26
&\textbf{-0.29}
&67.39
&\ul{0.14}
&58.98
&\textbf{-0.18}\\
+\methname
&\textbf{53.39}
&\textbf{47.44}
&\ul{53.52}
& \ul{0.13}
& \ul{68.60}
& \textbf{0.08}
& \ul{60.24}
& \ul{0.18}\\
\midrule
C-LoRA
&54.91
&\textbf{48.06}
& \ul{58.56}
& 3.65
& \ul{75.72}
& 3.93
& \ul{65.37}
& 3.79\\
+$\mathcal{L}_{kl}$
&\ul{57.50}
&47.70
&58.29
&\textbf{0.79}
&75.12
& \textbf{1.24}
&64.72
&\textbf{1.36}\\
+\methname
&\textbf{58.12}
&\ul{48.05}
&\textbf{59.33}
& \ul{1.21}
& \textbf{76.88}
& \ul{1.78}
& \textbf{66.56}
& \ul{1.80}\\
\midrule
DitHub
&61.32
&\ul{47.19}
&\textbf{63.84}
& 2.52
& \ul{82.91}
& 3.09
& \textbf{70.50}
& 2.81\\
+$\mathcal{L}_{kl}$
&\ul{62.69}
&45.30
&62.87
&\ul{0.18}
&82.27
&\ul{0.75}
&\ul{70.29}
&\ul{0.86}\\
+\methname
&\textbf{63.76}
&\textbf{47.49}
&\ul{63.28}
& \textbf{-0.48}
&\textbf{83.14}
& \textbf{0.28}
& 70.14
& \textbf{-0.26}\\
\bottomrule
\end{tabular}}
\caption{{Comprehensive evaluation of incremental adaptation and forgetting.}
We report overall incremental performance ({Avg} and {ZCOCO}), new-task detection performance ($AP^n$, $AP_{50}^n$, and $AP_{75}^n$) together with their corresponding forgetting scores ($F_{AP}$, $F_{AP_{50}}$, and $F_{AP_{75}}$).
Bold indicates the best results, and underline indicates the second-best results.}
\label{tab:new_forgetting}
\end{table*}

\subsection{Experiments Details}
\textbf{Datasets.}
Following prior IVLOD works \cite{ZiRa,DitHub}, we evaluate on {ODinW-13}, {ODinW-O}, AODRaw and MS COCO. 
ODinW-13 \cite{DBLP:journals/corr/abs-2204-08790,DBLP:conf/cvpr/LiZZYLZWYZHCG22} contains 13 sub-datasets from diverse domains and evaluates incremental adaptation under domain shifts.
ODinW-O \cite{DitHub} is derived from ODinW-35 with recurring-class tasks only, reflecting more realistic class-overlapping incremental scenarios.
AODRaw \cite{li2025towards} is a RAW object detection benchmark with high-resolution real RAW images captured under diverse illumination and weather conditions, making it well suited for evaluating continual adaptation across condition-varying tasks.
MS COCO \cite{DBLP:conf/eccv/LinMBHPRDZ14} is a large-scale benchmark of common objects in complex everyday scenes with rich contextual information.

\noindent\textbf{Evaluation Metrics.}
We use mAP as the primary detection metric. 
For incremental downstream performance, we report the average mAP over all tasks, denoted as \textbf{Avg}. 
To evaluate zero-shot retention, we report \textbf{ZCOCO}, the zero-shot mAP on the MS COCO validation set. 
Thus, \textbf{Avg} measures downstream adaptation quality, whereas \textbf{ZCOCO} measures the preservation of pre-trained open-vocabulary generalization. 
We additionally report the standard continual-learning forgetting metric $F$, computed for each task as the mAP measured immediately after learning that task minus the corresponding mAP after training all tasks.

\noindent\textbf{Implementation Details.}
All experiments are conducted on 2 NVIDIA RTX 4090 GPUs. 
We adopt {GroundingDINO}  with the Swin-Tiny as the backbone detector and integrate AQPO into the original incremental baselines without changing their detector architecture or inference pipeline. Concretely, our selector loss is directly added to the original baseline loss, so AQPO acts as a plug-in training-time query-selection strategy. 
We set the number of sampled query subsets to $N=8$, the probability-decay factor to $\lambda=0.18$, and the loss weight to $w=0.1$. 

\subsection{Main Result}
\label{sec:main_result}

Tables~\ref{tab:main} ,~\ref{tab:odwinwo} and \ref{tab:aodraw} report the main results on ODinW-13, ODinW-O, and AODRaw, respectively. We compare with representative incremental and detector-adaptation baselines, including TFA~\cite{TFA}, iDETR~\cite{iDETR}, AT~\cite{AT}, OW-DETR~\cite{OW-DETR}, CL-DETR~\cite{CL-DETR}, ZiRA~\cite{ZiRa}, and DitHub~\cite{DitHub}. We also build two LoRA-based sequential fine-tuning baselines, task-wise T-LoRA and class-wise C-LoRA, and integrate \methname into T-LoRA, C-LoRA, and DitHub to evaluate its compatibility with different GroundingDINO-based adaptation strategies.

On ODinW-13, \methname consistently improves the average incremental performance across all three frameworks, while maintaining comparable zero-shot COCO performance. Notably, when applied to the stronger DitHub baseline, \methname improves both Avg and ZCOCO, suggesting that the proposed query policy optimization can enhance downstream adaptation without weakening the inherited open-vocabulary capability. On ODinW-O, where tasks contain recurring classes and the incremental setting is more class-overlapping, \methname also brings clear gains in Avg, with ZCOCO generally preserved or improved, further indicating its robustness under different incremental protocols. On AODRaw, which contains condition-varying tasks under diverse illumination and weather, \methname improves the overall performance over DitHub and achieves stronger results on most adverse-condition domains, showing its effectiveness beyond standard ODinW benchmarks. These aggregate results support our motivation that on-policy query optimization can improve incremental adaptation while largely preserving zero-shot capability.

\begin{figure}[t]
\centering
\includegraphics[width=\linewidth]{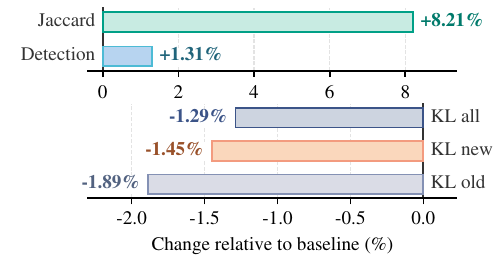}
\caption{Averaged relative changes of query-index overlap, detection performance, and query-confidence KL divergence for AQPO over the DitHub baseline on ODinW-13.}
\label{fig: dit_aqpo_metrics}
\end{figure}

\begin{figure}[t]
\centering
\includegraphics[width=\linewidth]{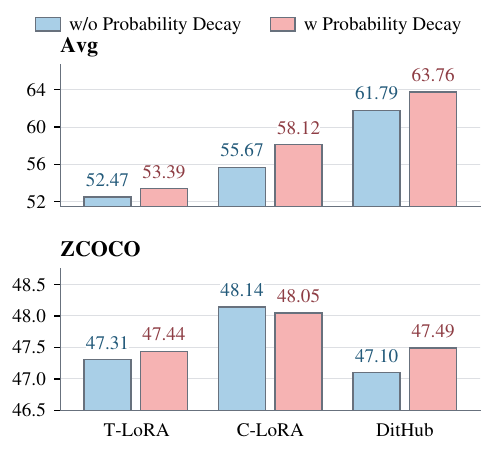}
\caption{
Ablation of probability decay on ODinW-13. The top panel reports {Avg}, and the bottom panel reports {ZCOCO} across three baseline methods.
}
\label{fig: w/o_decay}
\end{figure}

\subsection{Analysis of New-Task Adaptation and Forgetting}
\label{sec:forgetting_analysis}

Table~\ref{tab:new_forgetting} provides a more detailed evaluation of the balance between current-task learning and forgetting. Here, $\mathcal{L}_{kl}$ denotes a direct score-level KL regularizer that constrains the current query-score distribution to stay close to that of the previous model on current-task images. Although this constraint can reduce forgetting in several cases, it often suppresses new-task detection performance and may even hurt zero-shot COCO performance, especially when applied to stronger baselines. This confirms our motivation that query scores alone are an imperfect proxy for preserving the old detector distribution, since they are marginal pre-decoder confidences and can only be constrained on current-task data in the replay-free setting. In contrast, \methname achieves the best overall Avg across all three baselines while maintaining competitive or better ZCOCO performance. More importantly, \methname consistently preserves strong new-task AP and substantially reduces forgetting scores, showing a better trade-off than rigid score-level KL regularization. These results support the key design of AQPO: on-policy sampling provides a soft local reweighting of the detector-induced query distribution for forgetting mitigation, while advantage-guided rewards reinforce detection-beneficial query subsets, thereby largely maintaining current-task adaptation.

\subsection{Analysis of Query Distribution}
\label{sec:query_distribution_analysis}
We conduct this analysis on DitHub to examine how AQPO affects query behavior during incremental adaptation. Figure~\ref{fig: dit_aqpo_metrics} analyzes how AQPO changes the query behavior of the adapted detector. Jaccard measures the overlap between the Top-$N_q$ query indices selected by the old and new models, Detection denotes the average detection performance of the new model, and KL all, KL new, and KL old measure the KL divergence between old and new query-confidence distributions over all queries, the Top-$N_q$ queries selected for new-task samples, and the Top-$N_q$ queries selected for old-task samples, respectively. Compared with the baseline, AQPO increases query-index overlap and detection performance, while reducing KL divergence across all query sets. This indicates that AQPO does not improve adaptation by aggressively shifting the query distribution; instead, it keeps query selection closer to the original detector while still improving detection quality. These results support our motivation that on-policy local reweighting helps reduce distributional drift related to forgetting, and advantage-guided optimization helps largely maintain current-task adaptation by reinforcing detection-beneficial query subsets.

\subsection{Analysis of Probability Decay Sampling}
\label{sec:prob_decay_analysis}
Figure~\ref{fig: w/o_decay} compares AQPO with and without probability decay. Adding probability decay consistently improves Avg across T-LoRA, C-LoRA, and DitHub, while keeping ZCOCO comparable or even improved in most cases. This indicates that probability decay provides controlled query exploration rather than simply perturbing the query distribution. By reducing the repeated selection of already sampled queries, it encourages more diverse candidate subsets and yields more informative advantage signals, which improves incremental adaptation while largely preserving zero-shot capability.

\section{Conclusion}

In this work, we studied Incremental Vision-Language Object Detection from the perspective of training-time query selection. We identify deterministic Top-$N_q$ selection in GroundingDINO as an underexplored discrete decision process, where directly optimizing queries selected by the pre-update policy on current-task data may shift the query distribution and lead to forgetting. To address this issue, we proposed AQPO, a plug-in advantage-guided query policy optimization strategy for GroundingDINO-based IVLOD. AQPO samples multiple query subsets from the detector-induced query policy with probability decay, evaluates them using Hungarian-matched detection quality, and updates the query policy through group-relative advantage reweighting. This process can be viewed as a soft local KL-proximal reweighting from the pre-update policy to the post-update policy, encouraging the adapted query policy to stay close to the original one and helping preserve previous-task information. Meanwhile, advantage-guided reweighting reinforces detection-beneficial query subsets, largely maintaining current-task adaptation. Extensive experiments across different benchmarks and baselines demonstrate that AQPO improves incremental detection performance and forgetting metrics while preserving the inherited zero-shot capability of open-vocabulary detectors.

\input{Appendix}

\bibliography{aaai2027}

\end{document}

%% file: Appendix.tex
\clearpage
\appendix
\onecolumn

\section{A. Algorithm of AQPO}
\label{sec:algorithm}

\begin{algorithm}[t]
\caption{Advantage-Guided Query Policy Optimization (AQPO)}
\label{alg:aqpo}
\begin{algorithmic}
\REQUIRE Current-task sample $(\mathbf{x}, \mathbf{X}_T, G)$;
model parameters $\mathbf{\Theta}$; subset number $N$;
subset size $N_q$; decay factor $\lambda$; loss weight $w$
\ENSURE Policy optimization loss $\mathcal{L}_{\mathrm{pol}}$

\STATE Construct the base query policy
$\pi_{\mathbf{\Theta}}(\cdot \mid \mathbf{x})$

\FOR{$k = 1$ to $N$}
    \STATE Sample one query subset $S^{(k)}$ without replacement
    \STATE Decode selected queries and compute Hungarian-matched
    rewards $\{R_m^{(k)}\}_{m=1}^{|G|}$
    \STATE Update sampling policy:
    \[
    \pi_i^{(k+1)}
    =
    \frac{\pi_i^{(k)}(1-\lambda)^{\mathbb{I}[i\in S^{(k)}]}}
    {\sum_{j=1}^{M}\pi_j^{(k)}(1-\lambda)^{\mathbb{I}[j\in S^{(k)}]}}
    \quad \text{// Sampling}
    \]
\ENDFOR

\STATE Compute subset-level advantage:
\[
\widehat{A}^{(k)}
=
\frac{1}{|G|}\sum_{m=1}^{|G|}
\frac{R_m^{(k)}-\mu_m}{\mathrm{std}_m}
\quad \text{// Group-relative advantage}
\]

\STATE Compute policy optimization loss:
\[
\mathcal{L}_{\mathrm{pol}}
=
-\frac{1}{N}\sum_{k=1}^{N}
\widehat{A}^{(k)}
\log \widetilde{p}_{\mathbf{\Theta}}(S^{(k)}\mid \mathbf{x})
\]

\RETURN $\mathcal{L}_{\mathrm{pol}}$
\end{algorithmic}
\end{algorithm}

\section{B. Derivation and Interpretation of AQPO}
\label{app:aqpo_derivation}

In this section, we provide a selector-level interpretation of AQPO. The goal is not to prove a global forgetting bound for the non-convex GroundingDINO detector. Instead, we explain why AQPO is consistent with the motivation in the main paper: the query policy before current-task adaptation is expected to preserve more previous-task information, and AQPO performs an on-policy local reweighting around this pre-update policy. This can be interpreted as a soft KL-proximal update for forgetting mitigation. Meanwhile, advantage-guided reweighting reinforces detection-beneficial query subsets and suppresses inferior ones, thereby largely maintaining current-task adaptation.

\paragraph{Notation and pre-update query policy.}
Consider task $t$ in IVLOD. The current-task training set is denoted as $\mathcal{D}_t=\{(\mathbf{x},G)\}$, where $\mathbf{x}\in\mathbb{R}^{H\times W\times 3}$ is an input image, and $G=\{(\mathbf{b}_m,c_m)\}_{m=1}^{|G|}$ is the ground-truth set. Here, $\mathbf{b}_m\in[0,1]^4$ is the normalized bounding box of the $m$-th object, and $c_m\in\mathcal{C}_t$ is its class label. Let $\mathbf{\Theta}_{t-1}\in\mathbb{R}^{P}$ denote the detector parameters before learning task $t$, and let $\mathbf{\Theta}\in\mathbb{R}^{P}$ denote the parameters during current-task adaptation, where $P$ is the number of trainable parameters.

For an image $\mathbf{x}$, GroundingDINO produces image tokens $\mathbf{X}_I\in\mathbb{R}^{M\times d}$ and text tokens $\mathbf{X}_T\in\mathbb{R}^{N_T\times d}$, where $M$ is the number of image tokens, $N_T$ is the number of text tokens, and $d$ is the feature dimension. The text-conditioned pre-selection scores are denoted by
\begin{equation}
\mathbf{z}_{\mathbf{\Theta}}(\mathbf{x})
=
[z_1,\ldots,z_M]^\top
\in\mathbb{R}^{M}.
\end{equation}
AQPO converts these scores into an individual-query sampling distribution:
\begin{equation}
\boldsymbol{\pi}_{\mathbf{\Theta}}(\mathbf{x})
=
[\pi_{\mathbf{\Theta}}(1\mid\mathbf{x}),\ldots,
\pi_{\mathbf{\Theta}}(M\mid\mathbf{x})]^\top
\in\mathbb{R}^{M},
\end{equation}
where $\sum_{i=1}^{M}\pi_{\mathbf{\Theta}}(i\mid\mathbf{x})=1$ and $\pi_{\mathbf{\Theta}}(i\mid\mathbf{x})\ge 0$.

For the $k$-th sampled query subset, let
\begin{equation}
\mathbf{s}^{(k)}
=
(s_1^{(k)},\ldots,s_{N_q}^{(k)})
\in\{1,\ldots,M\}^{N_q}
\end{equation}
be the ordered draw sequence, where $N_q$ is the number of selected decoder queries and $s_{n_q}^{(k)}\neq s_{n_q'}^{(k)}$ for $n_q\neq n_q'$. The previous sampled subsets before the $k$-th subset are denoted as
\begin{equation}
\mathbf{s}^{(1:k-1)}
=
(\mathbf{s}^{(1)},\ldots,\mathbf{s}^{(k-1)}).
\end{equation}
Following the probability decay sampling in the main paper, the tractable likelihood of the ordered query subset is
\begin{equation}
\widetilde{p}_{\mathbf{\Theta}}
(\mathbf{s}^{(k)}\mid\mathbf{x},\mathbf{s}^{(1:k-1)})
=
\prod_{n_q=1}^{N_q}
\pi_{s_{n_q}^{(k)}}^{(k,n_q)}.
\end{equation}
For compact notation, we define the corresponding conditional query-subset policy as
\begin{equation}
\rho_{\mathbf{\Theta}}^{(k)}
(\mathbf{s}\mid\mathbf{x},\mathbf{s}^{(1:k-1)})
\triangleq
\widetilde{p}_{\mathbf{\Theta}}
(\mathbf{s}\mid\mathbf{x},\mathbf{s}^{(1:k-1)}),
\quad
\mathbf{s}\in\mathcal{S}_{N_q},
\label{eq:app_selector_policy}
\end{equation}
where $\mathcal{S}_{N_q}$ denotes the space of ordered query subsets of length $N_q$ sampled without replacement from $M$ candidate image tokens.

Before current-task adaptation, the detector is parameterized by $\mathbf{\Theta}_{t-1}$. Therefore, the pre-update query policy is
\begin{equation}
\rho_{\mathbf{\Theta}_{t-1}}^{(k)}
(\cdot\mid\mathbf{x},\mathbf{s}^{(1:k-1)}).
\end{equation}
Since $\mathbf{\Theta}_{t-1}$ is obtained before fitting the current task, this policy is expected to preserve more previous-task routing information than a policy aggressively optimized on $\mathcal{D}_t$. Directly fitting deterministic Top-$N_q$ queries on current-task data may shift this query distribution toward the new task, causing policy drift and increasing the risk of forgetting. AQPO instead starts from the detector-induced policy and performs reward-guided local reweighting around it.

\subsection{AQPO as On-Policy Local KL-Proximal Reweighting}
\label{app:on_policy_local_reweighting}

At one local optimization step, let $\bar{\mathbf{\Theta}}\in\mathbb{R}^{P}$ denote the behavior parameters used to sample query subsets and compute rewards. At the beginning of task $t$, $\bar{\mathbf{\Theta}}=\mathbf{\Theta}_{t-1}$; during training, $\bar{\mathbf{\Theta}}$ denotes the current detector before the local update. Thus, the behavior query policy before this local update is
\begin{equation}
\rho_{\bar{\mathbf{\Theta}}}^{(k)}
(\cdot\mid\mathbf{x},\mathbf{s}^{(1:k-1)}).
\end{equation}

Given the sampled subset $S^{(k)}$ or its ordered sequence $\mathbf{s}^{(k)}$, the decoder produces $N_q$ predictions. The Hungarian matcher constructs a cost matrix
\begin{equation}
\mathbf{C}^{(k)}
\in
\mathbb{R}^{N_q\times |G|},
\end{equation}
where $\mathbf{C}^{(k)}_{i,m}$ is the matching cost between the $i$-th decoder prediction and the $m$-th ground-truth object. Let
\begin{equation}
\sigma^{(k)}:\{1,\ldots,|G|\}\to\{1,\ldots,N_q\}
\end{equation}
be the Hungarian assignment. The matched cost for object $m$ is
\begin{equation}
C_m(\mathbf{x},S^{(k)})
=
\mathbf{C}^{(k)}_{\sigma^{(k)}(m),m},
\qquad
m=1,\ldots,|G|.
\end{equation}
AQPO converts the matched cost into a reward:
\begin{equation}
R_m^{(k)}
=
-
\mathrm{stopgrad}
\big(
C_m(\mathbf{x},S^{(k)})
\big),
\label{eq:app_reward}
\end{equation}
where $\mathrm{stopgrad}(\cdot)$ blocks gradients through the reward computation. Therefore, the query policy is updated only through the log-likelihood term.

For each ground-truth object $m$, define the reward vector over the $N$ sampled subsets as
\begin{equation}
\mathbf{R}_m
=
[R_m^{(1)},\ldots,R_m^{(N)}]^\top
\in\mathbb{R}^{N}.
\end{equation}
Its group mean and standard deviation are
\begin{equation}
\mu_m
=
\frac{1}{N}
\sum_{k=1}^{N}
R_m^{(k)},
\quad
\nu_m
=
\sqrt{
\frac{1}{N}
\sum_{k=1}^{N}
\big(
R_m^{(k)}-\mu_m
\big)^2
}.
\end{equation}
The subset-level group-relative advantage is then defined as
\begin{equation}
\begin{aligned}
\widehat{A}^{(k)}
=
\frac{1}{|G|}
\sum_{m=1}^{|G|}
\frac{
R_m^{(k)}-\mu_m
}{
\nu_m
},\\
\widehat{\mathbf{A}}
=
[
\widehat{A}^{(1)},\ldots,\widehat{A}^{(N)}
]^\top
\in\mathbb{R}^{N}.
\label{eq:app_group_advantage}
\end{aligned}
\end{equation}
In practice, a small constant can be added to $\nu_m$ for numerical stability.

AQPO optimizes the query policy with the advantage-weighted negative log-likelihood:
\begin{equation}
\mathcal{L}_{\mathrm{pol}}
=
-
\frac{1}{N}
\sum_{k=1}^{N}
\widehat{A}^{(k)}
\log
\widetilde{p}_{\mathbf{\Theta}}
(
\mathbf{s}^{(k)}
\mid
\mathbf{x},
\mathbf{s}^{(1:k-1)}
).
\label{eq:app_policy_loss}
\end{equation}
Equivalently, using Eq.~\eqref{eq:app_selector_policy}, this objective can be written as
\begin{equation}
\mathcal{L}_{\mathrm{pol}}
=
-
\frac{1}{N}
\sum_{k=1}^{N}
\widehat{A}^{(k)}
\log
\rho_{\mathbf{\Theta}}^{(k)}
(
\mathbf{s}^{(k)}
\mid
\mathbf{x},
\mathbf{s}^{(1:k-1)}
).
\end{equation}
This objective is on-policy because the candidate query subsets are sampled from the detector-induced policy itself. It does not pull the selector toward an externally specified target distribution. Instead, it starts from the current detector-induced query policy and reallocates probability mass according to Hungarian-matched detection quality.

To make this local reweighting effect explicit, consider the following KL-regularized policy improvement problem for a fixed image $\mathbf{x}$, subset index $k$, and sampling history $\mathbf{s}^{(1:k-1)}$:
\begin{equation}
\begin{aligned}
q_{\eta}^{(k)}
(
\cdot
\mid
&\mathbf{x},
\mathbf{s}^{(1:k-1)}
)
=
\arg\max_{q\in\Delta(\mathcal{S}_{N_q})}
\Bigg\{
\mathbb{E}_{\mathbf{s}\sim q}
\left[
A_{\bar{\mathbf{\Theta}}}^{(k)}(\mathbf{s})
\right]
\\
&
-
\frac{1}{\eta}
\mathrm{KL}
\left(
q(
\cdot
\mid
\mathbf{x},
\mathbf{s}^{(1:k-1)}
)
\middle\|
\rho_{\bar{\mathbf{\Theta}}}^{(k)}
(
\cdot
\mid
\mathbf{x},
\mathbf{s}^{(1:k-1)}
)
\right)
\Bigg\}.
\end{aligned}
\label{eq:app_kl_regularized_problem}
\end{equation}
Here, $q_{\eta}^{(k)}$ is the locally reweighted query-subset distribution, $A_{\bar{\mathbf{\Theta}}}^{(k)}(\mathbf{s})$ denotes the population counterpart of the group-relative advantage estimated by Eq.~\eqref{eq:app_group_advantage}, $\eta>0$ is an effective reweighting scale, and $\Delta(\mathcal{S}_{N_q})$ denotes the probability simplex over $\mathcal{S}_{N_q}$. Eq.~\eqref{eq:app_kl_regularized_problem} is not an additional training loss. It is introduced only to characterize the local target distribution implicitly induced by advantage-guided reweighting.

Solving Eq.~\eqref{eq:app_kl_regularized_problem} gives
\begin{equation}
q_{\eta}^{(k)}
(
\mathbf{s}
\mid
\mathbf{x},
\mathbf{s}^{(1:k-1)}
)
=
\frac{
\rho_{\bar{\mathbf{\Theta}}}^{(k)}
(
\mathbf{s}
\mid
\mathbf{x},
\mathbf{s}^{(1:k-1)}
)
\exp
\left(
\eta
A_{\bar{\mathbf{\Theta}}}^{(k)}(\mathbf{s})
\right)
}{
Z_{\eta}^{(k)}
(
\mathbf{x},
\mathbf{s}^{(1:k-1)}
)
},
\label{eq:app_exp_reweighted_policy}
\end{equation}
where the normalizer is
\begin{equation}
\begin{aligned}
Z_{\eta}^{(k)}
(
\mathbf{x},
\mathbf{s}^{(1:k-1)}
)
=
\sum_{\mathbf{s}'\in\mathcal{S}_{N_q}}
\rho_{\bar{\mathbf{\Theta}}}^{(k)}
(
\mathbf{s}'
\mid
\mathbf{x},
\mathbf{s}^{(1:k-1)}
)
\cdot
\exp
\left(
\eta
A_{\bar{\mathbf{\Theta}}}^{(k)}(\mathbf{s}')
\right).
\end{aligned}
\end{equation}
Eq.~\eqref{eq:app_exp_reweighted_policy} shows that the post-update target policy is obtained by reweighting the pre-update behavior policy itself. Query subsets with larger advantages receive higher probability, while inferior subsets are down-weighted. This is consistent with the on-policy reweighting view of policy-gradient methods \cite{RL_Razor}.

The local KL displacement from the pre-update behavior policy to the locally reweighted policy can be quantified as follows. Define
\begin{equation}
\begin{aligned}
\psi(\eta)
=
\log
Z_{\eta}^{(k)}
(
\mathbf{x},
\mathbf{s}^{(1:k-1)}
)=
\log
\mathbb{E}_{\mathbf{s}\sim
\rho_{\bar{\mathbf{\Theta}}}^{(k)}
}
\left[
\exp
\left(
\eta
A_{\bar{\mathbf{\Theta}}}^{(k)}(\mathbf{s})
\right)
\right].
\end{aligned}
\end{equation}
Then,
\begin{equation}
\begin{aligned}
\mathrm{KL}
\left(
q_{\eta}^{(k)}
\middle\|
\rho_{\bar{\mathbf{\Theta}}}^{(k)}
\right)
=
\eta
\mathbb{E}_{\mathbf{s}\sim q_{\eta}^{(k)}}
\left[
A_{\bar{\mathbf{\Theta}}}^{(k)}(\mathbf{s})
\right]
-
\psi(\eta).
\end{aligned}
\label{eq:app_exact_kl}
\end{equation}
Using a Taylor expansion around $\eta=0$, we have
\begin{equation}
\begin{aligned}
&
\mathrm{KL}
\left(
q_{\eta}^{(k)}
\middle\|
\rho_{\bar{\mathbf{\Theta}}}^{(k)}
\right)
\\
&=
\frac{\eta^2}{2}
\mathrm{Var}_{\mathbf{s}\sim
\rho_{\bar{\mathbf{\Theta}}}^{(k)}
}
\left[
A_{\bar{\mathbf{\Theta}}}^{(k)}(\mathbf{s})
\right]
+
\mathcal{O}(\eta^3).
\end{aligned}
\label{eq:app_small_step_kl}
\end{equation}
Therefore, for a small reweighting scale, the KL displacement between the pre-update query policy and the locally reweighted post-update target is second-order in $\eta$. Applying AQPO throughout current-task training yields a sequence of such 
locally reweighted query policies. The one-step result above characterizes 
the local geometry of each policy update. Repeatedly applying these 
locally proximal updates nevertheless induces a cumulative optimization 
bias toward smaller query-policy drift: at every step, AQPO reallocates 
probability mass around the behavior policy that generated the sampled 
subsets, whereas direct deterministic fine-tuning does not possess this 
on-policy locality. 
This provides a soft local KL-proximal interpretation of AQPO: it does not impose a rigid score-level KL constraint, but it updates the query policy through a local reward-guided reallocation around the detector-induced policy.

At the beginning of task $t$, $\bar{\mathbf{\Theta}}=\mathbf{\Theta}_{t-1}$. Hence, the first local target $q_{\eta}^{(k)}$ remains close to the pre-update query policy
$\rho_{\mathbf{\Theta}_{t-1}}^{(k)}$. Since this pre-update policy is expected to preserve more previous-task routing information, keeping the adapted query policy locally close to it can preserve more previous-task information in the query distribution, which helps mitigate forgetting. During training, the same reasoning applies locally to the evolving detector-induced policy. This should be understood as a local selector-level interpretation rather than a formal global forgetting bound.

The connection between Eq.~\eqref{eq:app_policy_loss} and Eq.~\eqref{eq:app_exp_reweighted_policy} can be further seen from a first-order expansion. For small $\eta$,
\begin{equation}
\begin{aligned}
q_{\eta}^{(k)}(\mathbf{s})
=
\rho_{\bar{\mathbf{\Theta}}}^{(k)}(\mathbf{s})
\Bigg[
1
+
\eta
\Bigg(
A_{\bar{\mathbf{\Theta}}}^{(k)}(\mathbf{s})
\quad
-
\mathbb{E}_{\mathbf{s}\sim
\rho_{\bar{\mathbf{\Theta}}}^{(k)}
}
\left[
A_{\bar{\mathbf{\Theta}}}^{(k)}(\mathbf{s})
\right]
\Bigg)
\Bigg]
+
\mathcal{O}(\eta^2).
\end{aligned}
\label{eq:app_first_order_distribution}
\end{equation}
The gradient of the maximum-likelihood objective toward $q_{\eta}^{(k)}$ at $\mathbf{\Theta}=\bar{\mathbf{\Theta}}$ is
\begin{equation}
\begin{aligned}
\nabla_{\mathbf{\Theta}}
\mathbb{E}_{\mathbf{s}\sim q_{\eta}^{(k)}}
\left[
\log
\rho_{\mathbf{\Theta}}^{(k)}(\mathbf{s})
\right]
\bigg|_{\mathbf{\Theta}=\bar{\mathbf{\Theta}}}
=
\eta
\mathbb{E}_{\mathbf{s}\sim
\rho_{\bar{\mathbf{\Theta}}}^{(k)}
}
\left[
A_{\bar{\mathbf{\Theta}}}^{(k)}(\mathbf{s})
\nabla_{\mathbf{\Theta}}
\log
\rho_{\mathbf{\Theta}}^{(k)}(\mathbf{s})
\right]_{\mathbf{\Theta}=\bar{\mathbf{\Theta}}}
+
\mathcal{O}(\eta^2),
\end{aligned}
\label{eq:app_first_order_pg}
\end{equation}
where the baseline term vanishes because
\begin{equation}
\mathbb{E}_{\mathbf{s}\sim
\rho_{\bar{\mathbf{\Theta}}}^{(k)}
}
\left[
\nabla_{\mathbf{\Theta}}
\log
\rho_{\mathbf{\Theta}}^{(k)}(\mathbf{s})
\right]_{\mathbf{\Theta}=\bar{\mathbf{\Theta}}}
=
\mathbf{0}
\in\mathbb{R}^{P}.
\end{equation}
Eq.~\eqref{eq:app_first_order_pg} has the same form as the policy-gradient estimator used by AQPO, up to the scale factor $\eta$. Therefore, AQPO can be interpreted as a sample-based first-order approximation to the KL-proximal reward reweighting step in Eq.~\eqref{eq:app_exp_reweighted_policy}.

\subsection{Why Advantage Reweighting Maintains Current-Task Adaptation}
\label{app:current_task_adaptation}

Probability decay sampling increases the diversity of candidate query subsets, but diverse exploration alone may include low-quality queries. AQPO avoids uniformly reinforcing all sampled subsets by using group-relative advantages derived from Hungarian-matched detection quality.

From Eq.~\eqref{eq:app_group_advantage}, for each object $m$, the normalized rewards are zero-centered across the $N$ sampled subsets:
\begin{equation}
\sum_{k=1}^{N}
\frac{
R_m^{(k)}-\mu_m
}{
\nu_m
}
=
0.
\end{equation}
Therefore,
\begin{equation}
\sum_{k=1}^{N}
\widehat{A}^{(k)}
=
0.
\label{eq:app_zero_sum_advantage}
\end{equation}
Eq.~\eqref{eq:app_zero_sum_advantage} indicates that AQPO performs relative probability reallocation within each sampled group. Since $R_m^{(k)}=-C_m(\mathbf{x},S^{(k)})$ after stop-gradient, a higher reward corresponds to a lower Hungarian-matched cost. Thus, query subsets with better current-task detection quality obtain positive advantages, while inferior subsets obtain negative advantages.

The policy loss in Eq.~\eqref{eq:app_policy_loss} therefore has the following effect:
\begin{equation}
\widehat{A}^{(k)}>0
\quad\Rightarrow\quad
\text{increase the likelihood of }
\mathbf{s}^{(k)},
\end{equation}
and
\begin{equation}
\widehat{A}^{(k)}<0
\quad\Rightarrow\quad
\text{decrease the likelihood of }
\mathbf{s}^{(k)}.
\end{equation}
Therefore, probability decay sampling only expands the candidate query subsets to be evaluated, while advantage-guided optimization decides which subsets should be reinforced. Detection-beneficial query subsets are assigned larger likelihood, whereas detection-unhelpful subsets are suppressed. This explains why AQPO can improve query exploration while largely maintaining current-task adaptation.

Finally, AQPO is jointly optimized with the original supervised detection loss:
\begin{equation}
\mathcal{L}_{\mathrm{total}}
=
\mathcal{L}_{\mathrm{det}}
+
w
\mathcal{L}_{\mathrm{pol}},
\label{eq:app_total_loss}
\end{equation}
where $\mathcal{L}_{\mathrm{det}}$ is the standard GroundingDINO detection loss and $w$ controls the strength of query policy optimization. Therefore, AQPO does not replace current-task classification and localization learning with unconstrained exploration. Instead, $\mathcal{L}_{\mathrm{det}}$ directly maintains supervised adaptation to the current task, while $\mathcal{L}_{\mathrm{pol}}$ adjusts which sampled query subsets receive more training emphasis. In this way, AQPO keeps the query update locally close to the pre-update policy for forgetting mitigation, while advantage-guided reweighting reinforces detection-beneficial query subsets and thereby maintains current-task adaptation.

\paragraph{Summary.}
AQPO can be interpreted as an on-policy, reward-guided local reweighting of the detector-induced query selection policy. Since the pre-update query policy is expected to preserve more previous-task information before current-task adaptation, the local KL-proximal interpretation suggests that AQPO can help retain more previous-task information in the query distribution and reduce forgetting. Meanwhile, group-relative advantages convert Hungarian-matched detection quality into relative reinforcement signals, increasing the likelihood of high-quality query subsets and suppressing inferior ones. This provides a coherent stability-plasticity explanation for AQPO in GroundingDINO-based IVLOD.

\section{C. Further Experiments}
\label{sec: Further_Experiments}

\input{Table/swin-b}

\input{Table/Random_Sampling}

\input{Table/few_shot}

\subsection{Performance on Different Backbone}
\label{sec:swinb}

To further verify the generalizability of AQPO across different GroundingDINO backbones, we additionally evaluate it on the stronger Swin-B backbone. Table~\ref{tab:swinb_aqpo_results} shows that AQPO consistently improves the average incremental performance over different baselines, including T-LoRA, C-LoRA, and DitHub, demonstrating that the proposed query policy optimization is not tied to a specific backbone capacity. The gains are observed across a broad range of ODinW tasks rather than being concentrated on a few individual datasets, suggesting that AQPO provides a generally effective training-time query exploration mechanism. Meanwhile, the zero-shot COCO performance is largely maintained, indicating that the improvement on incremental tasks does not come at the cost of substantially weakening the inherited open-vocabulary capability. These results further confirm that AQPO remains effective when applied to a stronger GroundingDINO backbone.

\subsection{Comparison with Random Sampling}
\label{sec}

Table~\ref{tab:sampling_strategy} further compares probability decay sampling with uniform random sampling. Probability decay achieves better Avg across all three baselines and maintains comparable ZCOCO, showing that AQPO benefits not merely from sampling multiple query subsets, but from how these subsets are constructed. Random sampling introduces diversity without considering the detector-induced query distribution, whereas probability decay starts from the model's own query policy and gradually expands exploration. This better matches our motivation of using on-policy local reweighting to control distributional shift, while advantage-guided rewards reinforce detection-beneficial query subsets for current-task learning.

\subsection{Sensitivity to Weighting Coefficient}\label{sec:w_analysis}
\begin{table}[t]
\centering
\setlength{\tabcolsep}{8pt}
\scalebox{1}{
\begin{tabular}{lcc}
\toprule
$w$ &  \textbf{Avg}& \textbf{ZCOCO} \\
\midrule

0.05 &  52.89&  {47.38}\\
0.10  & $\textbf{53.39}$& $\textbf{47.44}$\\
0.20  & 52.74& 47.39  \\
0.50  &  52.49& 47.40 \\
1.00    &  53.07& 47.33 \\
15.00   &  52.71 &47.40 \\
\bottomrule
\end{tabular}}
\caption{{Sensitivity to weighting coefficient $w$. Bold indicates the best result.}}
\label{tab:w}
\end{table}

Table~\ref{tab:w} reports the sensitivity of AQPO to the weighting coefficient $w$, which balances the query policy loss and the standard detection objective. The results show that AQPO remains stable across a broad range of $w$, with ZCOCO staying largely unchanged. The best overall performance is achieved at $w=0.1$, indicating that a moderate selector weight is sufficient to improve query adaptation without disrupting the original detection supervision. When $w$ becomes larger, the average performance tends to decline, suggesting that overly strong selector optimization may weaken the balance between query exploration and detector training.

\subsection{Performance on Few-Shot Setting}
\label{sec:few_shot}
Table.~\ref{tab:few_shot} further reports the results under few-shot incremental settings with $1$, $5$, and $10$ shots per class. A clear trend is that the benefit of \methname becomes more evident as the number of shots increases. Under the extremely sparse $1$-shot setting, the reward signal derived from each sampled query subset is inherently noisy and incomplete, which limits how reliably the query policy can distinguish truly informative query pathways from accidental high-score ones. As more shots become available, the supervision for each task becomes richer and more representative, allowing the model to capture more comprehensive and stable reward signals from Hungarian-matched detection quality. This, in turn, enables the advantage-guided policy optimization in \methname to more effectively favor informative query subsets and suppress suboptimal ones, leading to increasingly clear gains at $5$ and $10$ shots. These results suggest that the effectiveness of \methname is closely tied to the quality of the reward signal: once sufficient task evidence is available, improving query exploration can more reliably translate into better few-shot incremental adaptation.

%% file: Table/swin-b.tex
\begin{table*}[t]
\centering
\setlength{\tabcolsep}{4.2pt}
\renewcommand{\arraystretch}{1.12}
\resizebox{\textwidth}{!}{
\begin{tabular}{l>{\columncolor{gray!22}}ccccccccccccccc}
\toprule
Method & \textbf{Avg} & \textbf{ZCOCO} & Ae & Aq & Co & Eg & Mu & Pa & Pv & Pi & Po & Ra & Sh & Th & Ve \\
\midrule
G-Dino 
& 59.89 & 56.47 & 33.32 & 43.26 & 72.98 & 74.90 & 37.67 & 59.14 & 70.30 & 73.56 & 48.42 & 67.30 & 62.61 & 70.69 & 64.48 \\
\midrule
T-LoRA 
& 60.76 & \textbf{56.48} & 31.97 & \textbf{43.32} & 74.25 & 74.83 & 37.67 & {61.68} & 70.26 & 73.27 & 55.05 & 70.58 & {62.32} & \textbf{70.71} & 64.00 \\
+AQPO 
& \textbf{62.08} & 56.45 & \textbf{32.21} & 43.15 & \textbf{75.01} & \textbf{75.26} & \textbf{38.06} & \textbf{65.05} & \textbf{70.30} & \textbf{74.61} & \textbf{59.76} & \textbf{75.43} & \textbf{62.91} & {70.52} & \textbf{64.82} \\										
\midrule
C-LoRA 
& 62.21 & \textbf{56.01} & 34.46 & 47.50 & \textbf{73.77} &{75.20} & 39.53 & 61.68 & {71.43} & 71.84 & 55.88 & 69.41 & \textbf{66.09} & 75.14 & 66.76 \\
+AQPO 
& \textbf{64.92} & {55.90} & \textbf{38.50} & \textbf{49.83} & {73.75} & \textbf{75.45} & \textbf{42.88} & \textbf{65.05} & \textbf{71.49} & \textbf{74.07} & \textbf{59.33} & \textbf{76.87} & {65.10} & \textbf{83.47} & \textbf{68.23} \\						
\midrule
DitHub 
& 65.27 & 54.74 & {37.72} & 52.60 & 72.01 & {75.27} & 48.79 & 58.50 & \textbf{74.34} & 71.97 & \textbf{58.26} & \textbf{77.45} &  \textbf{66.87} & \textbf{82.68} & {72.06} \\
+AQPO
& \textbf{66.82} & \textbf{55.06} & \textbf{42.19} & \textbf{54.67} & \textbf{75.50} & \textbf{75.34} & \textbf{51.56} & \textbf{65.05} & {74.29} & \textbf{74.15} & 58.22 & 77.23 &{65.92} & 82.26 & \textbf{72.35} \\													
\bottomrule
\end{tabular}
}
\caption{Performance comparison on the Swin-B backbone. Bold indicates the better result within each compared pair.}
\label{tab:swinb_aqpo_results}
\end{table*}

%% file: Table/Random_Sampling.tex
\begin{table*}[t]
\vspace{-2mm}
\centering
\setlength{\tabcolsep}{4.2pt}
\renewcommand{\arraystretch}{1.12}
\resizebox{\textwidth}{!}{
\begin{tabular}{c>{\columncolor{gray!22}}cccccccccccccccc}
\toprule
Method & \textbf{Avg} &  \textbf{ZCOCO}& Ae & Aq & Co & Eg & Mu & Pa & Pv & Pi & Po & Ra & Sh & Th & Ve \\
\midrule
T-LoRA + Random
&   52.25 &47.35& 18.94 & 20.77 & 66.36 & 73.20 & \textbf{27.41} & \textbf{66.09} & 54.73 & 70.58 & 52.07 & {69.41} & 31.67 & \textbf{70.99} & \textbf{57.05} \\
+ Prob. Decay
&  \textbf{53.39}& \textbf{47.44} & \textbf{18.97} & \textbf{20.84} & \textbf{70.46} & \textbf{73.89} & {26.37} & {63.54} & \textbf{54.82} & \textbf{72.03} & \textbf{57.76} & \textbf{74.88} & \textbf{32.77} & 70.75 & {56.95} \\
\midrule
C-LoRA + Random
&  55.49 & \textbf{48.06}& 28.37 & 27.26 & 65.44 & \textbf{74.27} & 33.23 & \textbf{61.49} &{63.95} & 66.70 & 50.42 & {72.94} & {38.08} & \textbf{77.35} & {61.84} \\
+ Prob. Decay
& $\textbf{58.12}$& $48.05$  & $\textbf{33.56}$ & $\textbf{30.47}$ & $\textbf{72.59}$ & ${74.06}$ & $\textbf{35.61}$ & ${60.01}$ & $\textbf{64.08}$ & $\textbf{71.31}$ & $\textbf{56.55}$ & $\textbf{75.89}$ & $\textbf{39.67}$ & ${76.91}$ & $\textbf{64.81}$ \\
\midrule
DitHub + Random
& 57.92 &  46.99& 23.22 & 33.59 & 68.77 & 72.27 & 48.17 & {61.49} & 67.85 & 67.72 & 48.61 & {70.63} & 47.01 & 77.08 & 66.59 \\
+ Prob. Decay & $\textbf{63.76}$ & $\textbf{47.49}$ & $\textbf{37.51}$ & $\textbf{51.88}$ & $\textbf{72.29}$ & $\textbf{74.15}$ & $\textbf{55.08}$ & $\textbf{63.40}$ & $\textbf{70.80}$ & $\textbf{71.68}$ & $\textbf{55.96}$ & $\textbf{75.90}$ & $\textbf{52.60}$ & $\textbf{79.88}$ & $\textbf{67.73}$ \\
\bottomrule
% \vspace{-6mm}
\end{tabular}
}
\caption{Comparison of random sampling and probability decay sampling under different baseline methods. Bold indicates the better result within each compared pair.}
\label{tab:sampling_strategy}
\end{table*}

%% file: Table/few_shot.tex
\begin{table*}[t]
\centering
\resizebox{\textwidth}{!}{
\begin{tabular}{cl>{\columncolor{gray!22}}c*{14}{c}}
\toprule
Shots & Method & \textbf{Avg} & \textbf{ZCOCO} & Ae & Aq & Co & Eg & Mu & Pa & Pv & Pi & Po & Ra & Sh & Th & Ve \\
\midrule
$0$ & G-Dino & $46.70$ & $47.37$ & $19.10$ & $20.75$ & $64.72$ & $56.96$ & $25.39$ & $54.49$ & $54.80$ & $65.97$ & $22.08$ & $62.22$ & $32.84$ & $70.62$ & $57.15$ \\
\midrule

\multirow{7}{*}{1} & TFA & $39.50$ & $18.84$ & $18.25$ & $15.81$ & $63.90$ & $50.79$ & $28.47$ & $50.37$ & $29.49$ & $59.16$ & $21.90$ & $50.67$ & $19.86$ & $60.85$ & $43.97$ \\
& iDETR & $49.82$ & $44.61$ & $22.81$ & $23.24$ & $69.75$ & $61.43$ & $31.73$ & $56.27$ & $55.40$ & $62.44$ & $28.45$ & $60.33$ & $43.33$ & $73.64$ & $58.84$ \\
& AT & $46.23$ & $44.11$ & $21.55$ & $23.62$ & $66.60$ & $58.96$ & $27.68$ & $53.97$ & $54.58$ & $62.47$ & $26.94$ & $53.17$ & $20.37$ & $70.31$ & $60.71$ \\
& ZiRa & $50.20$ & $45.25$ & $19.91$ & $24.84$ & $68.82$ & $63.02$ & $37.02$ & $60.20$ & $55.11$ & $63.37$ & $28.26$ & $66.35$ & $38.97$ & $69.27$ & $57.43$ \\

& T-LoRA & $\textbf{48.27}$ & $\textbf{47.40}$ & $\textbf{19.09}$ & $20.32$ & $\textbf{72.31}$ & $65.00$ & $24.29$ & $\textbf{61.68}$ & $\textbf{54.74}$ & $\textbf{63.11}$ & $25.37$ & $61.09$ & $\textbf{32.71}$ & $\textbf{70.71}$ & $57.07$ \\
\rowcolor{gray!22}
& +\methname & $48.20$ & $47.37$ & $19.06$ & $\textbf{20.95}$ & $69.01$ & $\textbf{66.21}$ & $\textbf{25.47}$ & $60.40$ & $54.72$ & $62.42$ & $\textbf{26.45}$ & $\textbf{62.29}$ & $32.31$ & $70.19$ & $\textbf{57.18}$ \\

& C-LoRA & $50.45$ & $\textbf{48.29}$ & $\textbf{19.77}$ & $\textbf{22.07}$ & $\textbf{72.31}$ & $65.08$ & $31.06$ & $64.41$ & $58.55$ & $61.20$ & $\textbf{23.67}$ & $\textbf{67.01}$ & $\textbf{35.99}$ & $\textbf{71.39}$ & $63.35$ \\
\rowcolor{gray!22}
& +\methname & $\textbf{50.59}$ & $48.27$ & $19.38$ & $21.53$ & $71.14$ & $\textbf{65.48}$ & $\textbf{33.46}$ & $\textbf{65.45}$ & $\textbf{58.61}$ & $\textbf{62.70}$ & $23.61$ & $66.67$ & $35.60$ & $70.59$ & $\textbf{63.47}$ \\

& DitHub & $\textbf{50.94}$ & $46.85$ & $20.20$ & $\textbf{25.37}$ & $68.32$ & $\textbf{64.61}$ & $\textbf{43.67}$ & $\textbf{61.68}$ & $\textbf{59.93}$ & $\textbf{61.98}$ & $\textbf{23.61}$ & $62.25$ & $\textbf{36.16}$ & $69.67$ & $\textbf{64.79}$ \\
\rowcolor{gray!22}
& +\methname & $50.93$ & $\textbf{46.99}$ & $\textbf{20.60}$ & $24.71$ & $\textbf{72.31}$ & $63.91$ & $41.50$ & $60.40$ & $59.85$ & $61.73$ & $23.36$ & $\textbf{64.96}$ & $34.04$ & $\textbf{70.24}$ & $64.47$ \\

\midrule
\multirow{7}{*}{5} & TFA & $45.76$ & $26.43$ & $21.92$ & $22.30$ & $67.40$ & $60.72$ & $30.63$ & $53.56$ & $46.80$ & $63.60$ & $26.88$ & $56.26$ & $28.00$ & $64.28$ & $52.49$ \\
& iDETR & $51.65$ & $43.51$ & $25.69$ & $25.53$ & $70.42$ & $62.98$ & $49.98$ & $50.54$ & $54.85$ & $64.80$ & $33.24$ & $57.64$ & $42.36$ & $76.51$ & $56.92$ \\
& AT & $47.16$ & $43.67$ & $14.63$ & $24.97$ & $66.56$ & $64.19$ & $38.85$ & $42.03$ & $55.49$ & $65.20$ & $27.48$ & $52.68$ & $32.21$ & $71.23$ & $57.54$ \\
& ZiRa & $54.19$ & $45.53$ & $24.13$ & $30.92$ & $72.46$ & $66.34$ & $51.23$ & $56.27$ & $60.35$ & $67.44$ & $36.22$ & $60.18$ & $42.22$ & $77.18$ & $59.55$ \\

& T-LoRA & $50.51$ & $47.37$ & $18.81$ & $20.35$ & $\textbf{74.23}$ & $\textbf{68.59}$ & $25.09$ & $\textbf{69.34}$ & $\textbf{54.79}$ & $60.83$ & $33.59$ & $70.55$ & $32.92$ & $\textbf{70.37}$ & $\textbf{57.22}$ \\
\rowcolor{gray!22}
& +\methname & $\textbf{50.61}$ & $\textbf{47.39}$ & $\textbf{19.16}$ & $\textbf{20.88}$ & $73.83$ & $68.16$ & $\textbf{26.35}$ & $66.09$ & $54.72$ & $\textbf{64.06}$ & $\textbf{33.71}$ & $\textbf{70.83}$ & $\textbf{32.93}$ & $70.25$ & $56.95$ \\

& C-LoRA & $51.39$ & $\textbf{47.95}$ & $\textbf{21.91}$ & $21.90$ & $71.51$ & $67.11$ & $34.50$ & $60.61$ & $\textbf{60.24}$ & $61.66$ & $34.10$ & $70.43$ & $33.93$ & $\textbf{71.60}$ & $\textbf{58.57}$ \\
\rowcolor{gray!22}
& +\methname & $\textbf{52.01}$ & $47.90$ & $21.31$ & $\textbf{22.33}$ & $\textbf{72.72}$ & $\textbf{68.92}$ & $\textbf{35.20}$ & $\textbf{60.79}$ & $59.98$ & $\textbf{61.89}$ & $\textbf{34.55}$ & $\textbf{71.59}$ & $\textbf{38.02}$ & $70.34$ & $58.50$ \\

& DitHub & $54.83$ & $45.67$ & $25.87$ & $29.36$ & $72.68$ & $\textbf{69.13}$ & $51.18$ & $63.32$ & $\textbf{61.99}$ & $\textbf{61.53}$ & $34.94$ & $69.92$ & $34.69$ & $\textbf{74.47}$ & $\textbf{63.71}$ \\
\rowcolor{gray!22}
& +\methname & $\textbf{55.50}$ & $\textbf{46.62}$ & $\textbf{26.07}$ & $\textbf{29.39}$ & $\textbf{76.01}$ & $68.60$ & $\textbf{52.23}$ & $\textbf{63.53}$ & $61.87$ & $61.52$ & $\textbf{35.74}$ & $\textbf{71.69}$ & $\textbf{38.49}$ & $73.13$ & $63.30$ \\

\midrule
\multirow{7}{*}{10} & TFA & $46.61$ & $34.35$ & $21.17$ & $22.16$ & $66.82$ & $60.63$ & $32.35$ & $50.15$ & $55.54$ & $64.98$ & $27.59$ & $57.40$ & $28.14$ & $66.82$ & $52.11$ \\
& iDETR & $53.29$ & $43.54$ & $25.39$ & $27.70$ & $65.62$ & $67.58$ & $47.99$ & $60.20$ & $56.32$ & $63.93$ & $35.18$ & $59.37$ & $53.63$ & $74.70$ & $55.12$ \\
& AT & $47.34$ & $43.06$ & $18.73$ & $25.42$ & $69.77$ & $66.34$ & $35.84$ & $48.25$ & $53.39$ & $64.07$ & $28.89$ & $50.33$ & $32.50$ & $66.57$ & $55.37$ \\
& ZiRa & $54.86$ & $45.70$ & $25.01$ & $29.44$ & $69.59$ & $68.44$ & $54.72$ & $61.68$ & $59.69$ & $67.14$ & $36.05$ & $61.77$ & $48.30$ & $73.92$ & $57.47$ \\

& T-LoRA & $50.15$ & $\textbf{47.40}$ & $19.01$ & $20.74$ & $\textbf{72.07}$ & $\textbf{68.86}$ & $\textbf{26.14}$ & $57.96$ & $\textbf{54.75}$ & $63.90$ & $\textbf{37.20}$ & $71.65$ & $\textbf{33.27}$ & $69.91$ & $56.53$ \\
\rowcolor{gray!22}
& +\methname & $\textbf{50.76}$ & $47.39$ & $\textbf{19.15}$ & $\textbf{21.02}$ & $70.39$ & $68.34$ & $25.51$ & $\textbf{64.48}$ & $54.70$ & $\textbf{65.89}$ & $36.50$ & $\textbf{72.74}$ & $32.60$ & $\textbf{71.36}$ & $\textbf{57.23}$ \\

& C-LoRA & $52.13$ & $47.84$ & $\textbf{22.08}$ & $\textbf{23.33}$ & $70.85$ & $68.74$ & $\textbf{37.74}$ & $59.21$ & $60.19$ & $63.23$ & $\textbf{38.47}$ & $\textbf{73.66}$ & $29.60$ & $71.14$ & $59.48$ \\
\rowcolor{gray!22}
& +\methname & $\textbf{52.69}$ & $\textbf{47.89}$ & $21.53$ & $22.67$ & $\textbf{73.86}$ & $\textbf{69.07}$ & $36.08$ & $\textbf{60.79}$ & $\textbf{60.59}$ & $\textbf{65.33}$ & $36.82$ & $73.63$ & $\textbf{31.48}$ & $\textbf{72.46}$ & $\textbf{60.69}$ \\

& DitHub & $55.90$ & $46.15$ & $26.17$ & $\textbf{29.82}$ & $\textbf{72.70}$ & $68.79$ & $\textbf{52.50}$ & $64.14$ & $63.33$ & $62.59$ & $\textbf{37.46}$ & $70.94$ & $38.41$ & $\textbf{76.83}$ & $63.06$ \\
\rowcolor{gray!22}
& +\methname & $\textbf{56.36}$ & $\textbf{46.88}$ & $\textbf{26.89}$ & $29.80$ & $72.22$ & $\textbf{69.50}$ & $51.86$ & $\textbf{65.57}$ & $\textbf{64.08}$ & $\textbf{64.37}$ & $36.82$ & $\textbf{73.65}$ & $\textbf{38.63}$ & $75.79$ & $\textbf{63.47}$ \\

\bottomrule
\end{tabular}}
\caption{Comparison of mAP under different incremental few-shot settings on \odin{13}. \textbf{Avg} denotes the average over the 13 tasks, while \textbf{ZCOCO} reports zero-shot performance after incremental fine-tuning. Bold indicates better results.}
\label{tab:few_shot}
\end{table*}